\documentclass[letterpaper]{article} 
\usepackage{aaai2027}  
\usepackage[hyphens]{url}  
\usepackage{graphicx} 
\usepackage{natbib}  
\usepackage{caption} 
\usepackage{algorithm}
\usepackage{algorithmic}
\usepackage{graphicx}
\usepackage{amsthm}
\usepackage{amssymb} 
\usepackage{amsmath}
\usepackage{graphicx}
\usepackage{subcaption}
\usepackage{xcolor}
\usepackage{multirow}
\usepackage{booktabs}
\usepackage{colortbl}
\usepackage{comment}
\usepackage{enumitem}
\usepackage{newfloat}
\usepackage{listings}
\DeclareCaptionStyle{ruled}{labelfont=normalfont,labelsep=colon,strut=off} 
\floatstyle{ruled}
\newfloat{listing}{tb}{lst}{}
\floatname{listing}{Listing}

\usepackage{booktabs}

\title{Adaptive Contextual Calibration for Demonstration Shortcuts in In-Context Learning}
\author{
    Written by AAAI Press Staff\textsuperscript{\rm 1}\thanks{With help from the AAAI Publications Committee.}\\
    AAAI Style Contributions by Peter Patel Schneider,
    Sunil Issar,\\
    J. Scott Penberthy,
    George Ferguson,
    Hans Guesgen,
    Francisco Cruz\equalcontrib\corresponding,
    Marc Pujol-Gonzalez\equalcontrib\corresponding
}
\affiliations{
    \textsuperscript{\rm 1}Association for the Advancement of Artificial Intelligence\\

    1101 Pennsylvania Ave, NW Suite 300\\
    Washington, DC 20004 USA\\
    proceedings-questions@aaai.org
}

\title{Adaptive Contextual Calibration for Demonstration Shortcuts in In-Context Learning}
\author{
    Ruixuan Sun\textsuperscript{\rm 1},
    Fausto Giunchiglia\textsuperscript{\rm 1,2},
    Rui Song\textsuperscript{\rm 1}\corresponding
}

\affiliations{
    \textsuperscript{\rm 1}College of Computer Science and Technology,
Jilin University, Changchun, China\\
    \textsuperscript{\rm 2}Department of Information Engineering and Computer Science,\\
    University of Trento, Trento, Italy\\
    sunrx24@mails.jlu.edu.cn, fausto.giunchiglia@unitn.it,\\
    songrui@jlu.edu.cn
}

\begin{document}

\maketitle

\begin{abstract}
The emergence of In-Context Learning (ICL) has enabled Large Language Models (LLMs) to fully exploit their few-shot reasoning capabilities. However, ICL remains highly sensitive to contextual variations, resulting in biased and unstable predictions. To mitigate these issues, existing calibration methods stabilize the marginal label distribution of LLMs to enhance prediction reliability and confidence. Yet, these approaches commonly rely on fixed templates or static prior probabilities, limiting their adaptability to complex or diverse prompts and often leading to performance degradation in diverse scenarios. To overcome these limitations, this work proposes an Adaptive Contextual Calibration (ACC) framework that leverages a lightweight neural network to approximate the calibration process, effectively transforming calibration into a black-box forward computation. ACC employs multi-granularity sliding-window partitioning to extract multi-scale probability distributions, which are integrated with the original prediction patterns to fit gold labels and learn an optimal calibration strategy. We develop a theoretical analysis to demonstrate that ACC has a tighter theoretical error bound compared to other calibration methods, and extensive experiments demonstrate that ACC establishes state-of-the-art performance across a range of LLMs and calibration benchmarks. 
\end{abstract}

\section{Introduction} \label{sec:intro}
In recent years, Large Language Models (LLMs) have demonstrated remarkable In-Context Learning (ICL) capabilities, enabling them to infer from only a few examples, i.e., demonstrations, and thereby perform a wide range of natural language understanding tasks without the need for additional fine-tuning~\cite{BrownMRSKDNSSAA20}. However, a growing body of research has revealed that ICL is susceptible to shortcuts~\cite{SLSurvey2024}, whereby LLMs tend to rely excessively on semantic priors acquired during pre-training rather than genuinely learning the input-label mappings presented in the demonstrations~\cite{PanG0C23, JangJKJY24}. This makes the ICL process easily influenced by seemingly innocuous design choices, such as the order~\cite{LuBM0S22} or the verbaliser~\cite{HoltzmanWSCZ21}.

Consequently, an increasing number of studies have sought to improve the stability of ICL predictions, where calibration is one of the most common and convenient methods~\cite{GengCWKNG24}. Calibration refers to the process of adjusting a model’s output probability distributions so that they more accurately reflect the uncertainty of predictions and the marginal distribution of true labels, thereby enhancing the reliability and confidence of the predictions. An approach in this process involves introducing a prior through various methods to correct the original distribution, including domain conditional pointwise mutual information~\cite{HoltzmanWSCZ21}, content-free tokens~\cite{ZhaoWFK021}, target-domain text sampling~\cite{FeiHCB23, ZhouWPMCHR24, Reif024} and perturbing demonstrations~\cite{JangJKJY24}. However, these prior probability–based methods often struggle to adapt to tasks with different difficulty levels, leading to unstable performance across settings.

To overcome these challenges, this paper proposes \textbf{A}daptive \textbf{C}ontext \textbf{C}alibration (\textbf{ACC}). Instead of sampling to obtain prior probabilities for calibrating the original distribution, ACC employs a trainable nonlinear neural network to approximate the calibration process. To theoretically justify the soundness of ACC, we follow the framework established by Han et al.~\cite{ZhouWPMCHR24} to describe the general format of ICL-based calibration methods, and subsequently demonstrate that calibration methods based on nonlinear network fitting attain a tighter error bound. Building on this foundation, ACC employs a finite sliding window to partition each test instance into inside and outside window segments, and prompts LLMs to produce distinct probability distributions for these two segments. The differentiated distributions, together with window-related features, are fed into a nonlinear neural network that automatically learns the calibration mapping, with the objective of optimizing the fitted gold labels of the test samples. During inference, the same sliding-window sampling and feature extraction procedures are applied to unseen test samples, and the calibrated outputs are obtained through the calibration network. Experimental results on multiple commonly used calibration datasets and the latest LLMs confirm the effectiveness of the proposed method. Overall, the contributions are as follows: (i) This paper proposes an adaptive ICL calibration framework, ACC, which fits the calibration process by training a lightweight non-linear neural network. (ii) We provide a unified description of multiple calibration methods from the perspective of linear strategies, and theoretically demonstrate the superiority of ACC due to its non-linear nature. (iii) Experimental results on multiple LLMs and calibration tasks show that ACC significantly enhances calibration capability.

\section{Related Work}
\textbf{Shortcut in ICL.} Despite the impressive performance achieved by ICL, it remains susceptible to shortcut learning~\cite{SLSurvey2024}. This manifests as ICL being highly sensitive to irrelevant information in demonstrations, including the length of context~\cite{LiuLHPBPL24}, order of demonstrations~\cite{PezeshkpourH24}, the format of answers~\cite{PanG0C23}, and even the style of the text~\cite{TangKH023}. Some studies suggest that this stems from the knowledge acquired by LLMs during pre-training, rather than a thorough understanding of the context~\cite{ShiWXL24, PanG0C23}. Some studies point out that the process of instruction fine-tuning carries the risk of creating shortcuts~\cite{SunXLJCZ24}. Such shortcuts can compromise the model's robustness and generalization~\cite{0003L21}, affect its ethical alignment~\cite{LiuMTJ24}, and lead to hallucinations~\cite{JiLFYSXIBMF23}. Therefore, many studies focus on the ICL sensitivity issues arising from such shortcuts.

\noindent\textbf{ICL Calibration.} Calibration is a widely used strategy for mitigating the aforementioned issues, as it adjusts LLM output probabilities without requiring extensive fine-tuning. Existing methods estimate priors by perturbing test inputs with meaningless tokens~\cite{ZhaoWFK021}, sampling substitutions from the test set~\cite{FeiHCB23, ZhouWPMCHR24}, or drawing samples from a predefined source domain~\cite{WangL25}. Other approaches modify demonstrations to derive priors, thereby enhancing semantic alignment~\cite{Reif024, JangJKJY24}, while some adopt self-ensemble strategies that aggregate predictions across multiple conditions~\cite{LiZGKV25}. Unlike these linear or static calibration schemes, this work employs a nonlinear neural network to model the calibration process, improving adaptability. Nevertheless, distribution-based calibration remains limited in black-box settings, motivating separate research on black-box calibration~\cite{Xie2024Black}. Consistent with prior work, we focus on calibration in white-box scenarios.

\section{Predefined and Theoretical Analysis}

\begin{table}[t]
  \centering
  \setlength\tabcolsep{5pt}
  \renewcommand{\arraystretch}{0.2}
  \footnotesize
    \begin{tabular}{cc} \toprule
    Methods & Learning Term \\  \midrule
    CC~(\citeyear{ZhaoWFK021}) & $W=\operatorname{diag}(\hat{P})^{-1}, b=0$ \\
    DC~(\citeyear{FeiHCB23})  & $W=\textbf{I}, b=-\frac{1}{T}\sum_t P(y|text_j, \mathcal{C}) $\\
    BC~(\citeyear{ZhouWPMCHR24})    & $W=\textbf{I}, b=-\mathbb{E}_x[P(y|x,\mathcal{C})]$ \\
    ICC~(\citeyear{JangJKJY24})   &  As shown in Eq.~\ref{eq:icc}\\
    LOOC~(\citeyear{Reif024})  & $W=\operatorname{diag}(\hat{P})^{-1}, b=0$ \\
    SDC~(\citeyear{WangL25})   & $W = \operatorname{diag}(P_I)^{-1}, b=0$ \\  \bottomrule
    \end{tabular}%
  \caption{Learning terms in different calibration methods. }
  \label{tab:format}%
\end{table}%

Formally, the ICL process can be described as
\begin{equation}
\hat{y}
\;=\;
\arg\max_{y\in\mathcal{Y}}  p_{\mathcal{M}} \big(y \mid x_{\mathrm{test}},\mathcal{C}\big),
\end{equation}
where $\mathcal{C} = \{(x_i, y_i)\}_{i=1}^{K}$, $(x_i, y_i)$ denotes a pair of input text and corresponding label sample, $K$ is the number of samples in the demonstration, $\mathcal{M}$ is any LLM, $\hat{y}$ denotes prediction results of the LLM, and $\mathcal{Y}$ is the label space. Sometimes $\mathcal{C}$ may also include an instruction $\mathcal{I}$ to standardize the LLM's understanding of the task or the output format. 

\underline{\textbf{General Calibration Format.}} Regarding calibration methods, Han et al.~\cite{ZhouWPMCHR24} point out that the calibration process of many methods~\cite{ZhaoWFK021, FeiHCB23, ZhouWPMCHR24} can be formalized as $WP + b$, where $P$ represents the original ICL distribution, and different calibration methods may have different forms of $W$ and $b$. Some subsequent approaches, such as SDC~\cite{WangL25}, can also be expressed under this standardized formulation by setting $W = \operatorname{diag}(P_I)^{-1}$ and $b = 0$ where $P_I$ is the average distribution computed over all in-domain texts, thereby fitting into the same unified linear calibration framework. As for LOOC~\cite{Reif024}, it adopts the same calibration method as CC, except that $\hat{P}$ is obtained by sequentially excluding samples from the context.

Even for the complex form of ICC~\cite{JangJKJY24}, it can easily be transformed into the above format through simple modifications. Given the calibration process in ICC $\hat{y}=\arg\max_{y\in\mathcal{Y}}\frac{P}{\frac{1}{K}\sum_{i}^{K}(\lambda\cdot P_i+(1-\lambda)\cdot P_{R(i)})}$, it can be rewritten as $WP+b$ by setting 
\begin{equation} \label{eq:icc}
    W=\operatorname{diag}\!\left(
      \left[
        \frac{1}{K}\sum_{i=1}^{K}\bigl(\lambda P_i + (1-\lambda) P_{R(i)}\bigr)
      \right]^{-1}
    \right),
\end{equation}
and $b=0$. We summarize the above calibration methods in Table~\ref{tab:format}.

Inspired by these observations, we explore the error bound of the calibration process formalized as $WP + b$ through the following theorem, and investigate the possibility of using nonlinear neural networks to fit the calibration process.

\newtheorem{theorem}{Theorem}
\newtheorem{lemma}{Lemma}
\begin{theorem} \label{thm:1}
Let $P \in \mathbb{R}^K$ denote the ICL probability vector and $P^*$ the one-hot gold label. Let $f_{\mathrm{nonlin}}$ be a nonlinear calibration function trained on multiple sampled probabilities, and $f_{\mathrm{lin}}(p) = WP+b$ be the linear $WP+b$ calibration. Then, the nonlinear calibration $f_{\mathrm{nonlin}}$ achieves a tighter expected error upper bound than the linear calibration $f_{\mathrm{lin}}$.
\end{theorem}

\begin{lemma} \label{lemm:1}
For ICL, $f_{\mathrm{nonlin}}$ induces more flexible and better-aligned decision boundaries than $f_{\mathrm{lin}}$.
\end{lemma}

Due to space constraints, we place the proofs in Appendix~\ref{app:proof}. The above discussion demonstrates the formalized calibration paradigm and theoretically confirms the advantages of using nonlinear models to fit the calibration process by comparing error bounds. Motivated by this, we propose adaptive context calibration.

\section{Methodology}
\begin{figure*}[t]
    \centering
    \includegraphics[width=0.9\linewidth]{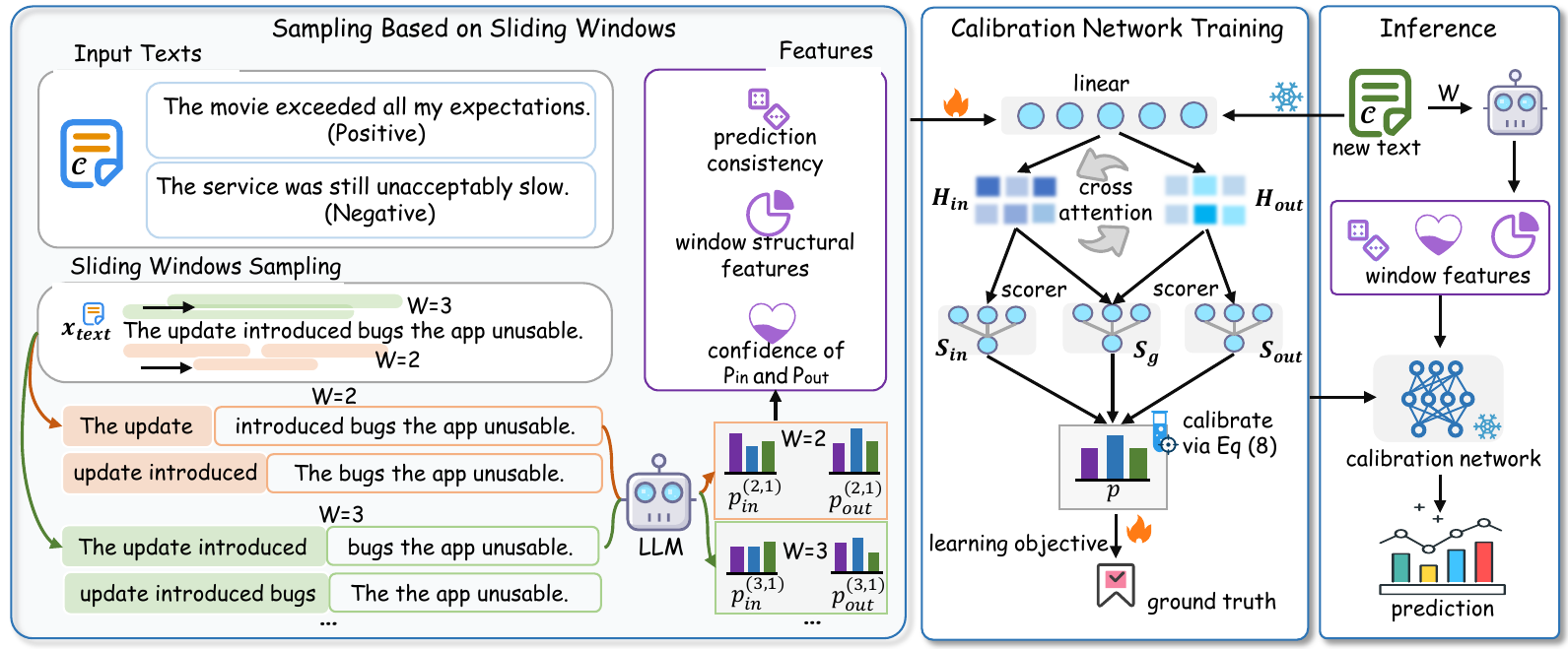}
    \caption{ACC execution flow.}
    \label{fig:model}
\end{figure*}
ACC primarily consists of three steps: sampling, training, and inference as shown in Figure~\ref{fig:model}. The sampling process uses sliding windows of varying sizes to partition test samples and obtain distributions under different conditions. The training process employs a calibration network based on the window related features, to fit the aforementioned distributions to the gold labels. The inference process similarly utilizes the output distributions of LLMs under different sliding windows for test samples as input, then obtains calibrated results.

\subsection{Sampling Based on Sliding Windows}
Existing methods typically rely on specially designed perturbation strategies to estimate an effective prior distribution, such as replacing the test text with content-free tokens~\cite{ZhaoWFK021} or constructing substitute test samples based on target-domain word sampling~\cite{FeiHCB23}. However, previous studies suggest that model predictions in ICL can be disproportionately influenced by specific local keywords, which may serve as shortcut signals exploited by the model~\cite{ZhouTY024}. Such shortcut-sensitive local tokens may introduce disproportionate prediction bias, making coarse-grained perturbation strategies insufficient for accurately estimating the underlying calibration prior. Therefore, to systematically construct diverse contextual perturbations while capturing the local predictive bias induced by potential shortcut tokens, ACC introduces a structured contextual perturbation strategy based on sliding-window perturbations.

Specifically, ACC partitions the input test text into complementary contextual segments and evaluates the model predictions under different contextual configurations. This design preserves local semantic coherence while generating multiple contextual variants by shifting the sliding window across the text. Each window position corresponds to a contextual configuration, enabling the model to observe prediction variations across neighboring text segments. Consequently, ACC captures fine-grained prediction shifts and provides richer supervisory signals for subsequent calibration.

Formally, ACC applies several sliding windows with size $w$ to the test text $x_{test}$, partitioning the text into the segment inside the window $x_{test}^{in}$ and the complementary segment outside the window $x_{test}^{out}$. Subsequently, the two segmented parts are recombined into separate prompts with the same $\mathcal{C}$, guiding the LLMs to produce two distinct output distributions
\begin{equation}
    p_{in} = p_{\mathcal{M}}\big(y \mid x_{\mathrm{test}}^{in},\mathcal{C}\big), p_{out} = p_{\mathcal{M}}\big(y \mid x_{\mathrm{test}}^{out},\mathcal{C}\big).
\end{equation}

As the sliding window moves across the test sample, multiple pairs of inner--outer segments are generated. Consequently, ACC obtains a set of output distributions
\begin{equation}
    \{p_{in}^{(i,1)}, p_{in}^{(i,2)}, \ldots, p_{in}^{(i,T)}\},
    \{p_{out}^{(i,1)}, p_{out}^{(i,2)}, \ldots, p_{out}^{(i,T)}\},
\end{equation}
where $T$ denotes the time step of sliding windows applied to $x_{test}$, $i$ denotes that the corresponding sliding window size is $w=i$. 

Moreover, to prevent semantic distortion caused by overly fine-grained sliding windows on very small fragments and to control both the number of samples and computational complexity, ACC first performs dependency parsing\footnote{We use SpaCy for dependency parsing.} on the text and partitions it into syntactically coherent \underline{\textbf{chunks}} before applying sliding-window sampling. Subsequently, we concatenate the relevant features and distributions of the window to obtain the input for the calibration network. Based on the different features, we categorize them into the following three types: (1) \textbf{Window structural features}, including number of chunks inside and outside the window, proportion of chunks inside the window, proportion of tokens inside and outside the window. (2) \textbf{Distribution confidence features}, including maximum values in $p_{in}$ and $p_{out}$. (3) \textbf{Prediction consistency features}, including the prediction results of $p_{in}$ and $p_{out}$, as well as the consistency between the two.

\subsection{Training of the Calibration Network}
The objective of the calibration network is to approximate the calibration process using the aforementioned inputs, with the goal of producing outputs that closely match the gold labels of the target task. First, for all discrete input feature, the calibration network employs a two-layer MLP with ReLU to map them into continuous representations $H\in \mathbb{R}^{n\times d}$ for subsequent processing, where $d$ is the total dimension of features and $n$ denotes the total number of samples both inside and outside all windows. $H$ should include the corresponding representations both inside and outside the window. Since the text inside the window is typically shorter, the text outside the window should theoretically have a greater impact, which prompts us to consider the features inside and outside the window separately. ACC separates the representations inside and outside the window from $H$ through a simple masking mechanism
\begin{equation}
    H_{in} = H\odot Mask_{in}, H_{out} = H\odot Mask_{out}.
\end{equation}
Here, $Mask$ is a matrix of the same shape as $H$, where the rows corresponding to the inside/outside window features are 1 and the rest are 0. Subsequently, to enhance the association between representations inside and outside the window, ACC employs two cross-attention networks to force interaction between them. The corresponding weighted representations are obtained as
\begin{equation}
    \tilde{H}_{in} = \text{softmax} \big( \frac{{H}_{in}{H}_{out}^{\top}}{\sqrt{d}} \big) {H}_{out}. 
\end{equation}
Similarly, $\tilde{H}_{out}$ can also be obtained in this way. Then, ACC evaluates $\tilde{H}_{in}$, $\tilde{H}_{out}$, and $H$ separately to obtain the importance scores of different components in the calibration process relative to the original distribution. This scoring process can be simulated using a nonlinear network
\begin{equation}
    S_{in} = \text{sigmoid}(W_{score}H_{in}),
\end{equation}
where $W_{score} \in \mathbb{R}^{d\times 1}$ and $\text{sigmoid}$ is used to compress the scores into the $[0, 1]$ interval. Similarly, $S_{out}$ and $S_{g}$ can also be obtained, which correspond to the contribution degree outside the window and the global contribution degree, respectively. 

\underline{\textbf{Simulating the Calibration Process.}} The calibration network comprehensively considers the calibration process as a computation based on different distributions and scores
\begin{equation} \label{eq:core}
    \hat{p} = \frac{p\big(1+S_g\sum_i^{|w|}(S_{in}^{(i)}p_{in}^{(i)}+S_{out}^{(i)}p_{out}^{(i)})\big)}{1+S_g\sum_i^{|w|}[(1-S_{in}^{(i)})p_{in}^{(i)}+(1-S_{out}^{(i)})p_{out}^{(i)}]},
\end{equation}
where $p$ is the original distribution, $|w|$ denotes the total number of sampling windows, and $S_{in}^{(i)}$ represents the contribution score of the text within the corresponding window, $S_{out}^{(i)}$ represents the contribution of the text outside the window. Since all scores are normalized, we use 1 - $S_{in}$ to represent the corresponding negative contribution. Therefore, the above calibration implies the weighted positive contribution of text segments inside and outside the window to the original distribution divided by their weighted negative contribution. Subsequently, we optimize the cross-entropy loss function to make $\hat{p}$ approach the one-hot distribution corresponding to label $y$, and optimize the scores in the calibration process through backpropagation.

\subsection{Inference Based on Adaptive Calibration}
The inference process employs the same window sampling method, utilizing LLMs to obtain multi-granular window features, which are then fed into the calibration network along with window-related features to derive the inference result. It is important to emphasize that the test samples used in this process have no overlap with the test samples from the training process. Therefore, once the calibration network is trained, it can be instantly applied to any relevant task.

\subsection{Relationship with General Calibration} 
Formally, Eq.~\ref{eq:core} can also be easily expressed in the general calibration form through setting $W=\frac{1+S_g\sum_i^{|w|}(S_{in}^{(i)}p_{in}^{(i)}+S_{out}^{(i)}p_{out}^{(i)})}{1+S_g\sum_i^{|w|}[(1-S_{in}^{(i)})p_{in}^{(i)}+(1-S_{out}^{(i)})p_{out}^{(i)}]}$ and $b=0$. In contrast, our method adaptively learns the weight $W$ through a neural network that dynamically generates $W$ based on the probability distributions inside and outside the context window. This design allows the calibration process to automatically adapt to varying input conditions. Compared to conventional linear calibrators with fixed coefficients, it offers greater modeling flexibility and more effectively captures complex contextual dependencies. This adaptive mechanism is the source of ACC’s non-linearity.

\begin{table*}[h]
  \centering
  \small
  \setlength\tabcolsep{9pt}
  \renewcommand{\arraystretch}{0.5}
    \begin{tabular}{cccccccccc|c}
          \toprule
          Models & sst2  & AGNews & financial  & Subj  & TREC  & ANLI  & RTE   & civil  & ethos  & \multicolumn{1}{l}{Average} \\ \midrule
    \rowcolor[rgb]{ .859,  .859,  .859} \multicolumn{11}{c}{\texttt{Llama3.2-1B}} \\
    ICL   & 89.86  & 82.83  & 66.99  & 44.47  & 53.59  & 30.87  & 33.59  & 37.34  & 36.25  & 52.87  \\
    CC    & 88.54  & 84.94  & 49.70  & 39.04  & 51.65  & 32.87  & 35.92  & 47.48  & 42.90  & 52.56  \\
    DC    & 94.01  & 84.27  & 55.14  & 45.45  & 59.59  & 33.00  & 36.56  & 56.08  & 60.96  & 58.34  \\
    ICC   & 93.24  & 79.13  & 63.90  & 36.79  & 59.25  & 31.90  & 51.38  & 53.49  & 58.09  & 58.57  \\
    SDC   & 89.87  & 80.87  & 65.86  & 45.96  & 56.68  & 28.87  & 36.21  & 59.99  & 61.25  & 58.40  \\
    ACC*   & 92.46  & 84.77  & 70.87  & 46.14  & 56.42  & 36.66  & 54.42  & 56.65  & 61.73  & \textbf{62.24}  \\
    
    \rowcolor[rgb]{ .859,  .859,  .859} \multicolumn{11}{c}{\texttt{Llama3.2-3B}} \\
    ICL   & 94.18  & 85.35  & 70.80  & 50.91  & 65.31  & 31.19  & 51.50  & 64.75  & 71.31  & 65.03  \\
    CC    & 95.06  & 87.37  & 46.92  & 64.58  & 62.79  & 31.14  & 56.55  & 42.46  & 56.26  & 60.35  \\
    DC    & 94.83  & 87.06  & 72.55  & 63.13  & 70.14  & 34.70  & 58.02  & 65.52  & 76.06  & 69.11  \\
    ICC   & 94.67  & 83.35  & 73.94  & 64.88  & 67.13  & 40.58  & 62.79  & 64.88  & 74.56  & 69.64  \\
    SDC   & 92.39  & 82.25  & 69.25  & 64.58  & 65.44  & 39.71  & 62.27  & 65.13  & 74.91  & 68.44  \\
    ACC*   & 95.72  & 87.49  & 72.39  & 66.56  & 69.59  & 41.50  & 62.97  & 67.04  & 76.90  & \textbf{71.13}  \\
    
    \rowcolor[rgb]{ .859,  .859,  .859} \multicolumn{11}{c}{\texttt{Qwen2.5-1.5B}} \\
    ICL   & 94.94  & 80.79  & 63.22  & 53.93  & 64.65  & 37.57  & 77.43  & 62.72  & 70.45  & 67.30  \\
    CC    & 95.55  & 78.80  & 42.03  & 42.16  & 55.59  & 24.74  & 52.38  & 55.34  & 53.10  & 55.52  \\
    DC    & 95.50  & 83.64  & 63.46  & 53.78  & 60.79  & 28.27  & 74.03  & 64.88  & 67.28  & 65.74  \\
    ICC   & 95.39  & 74.95  & 68.13  & 61.55  & 67.74  & 38.32  & 79.60  & 62.41  & 66.99  & 68.34  \\
    SDC   & 94.17  & 80.59  & 68.69  & 59.78  & 59.37  & 25.44  & 57.55  & 59.50  & 65.89  & 63.44  \\
    ACC*   & 95.66  & 83.98  & 65.60  & 70.21  & 71.39  & 39.39  & 79.04  & 66.42  & 71.00  & \textbf{71.41}  \\
    
    \rowcolor[rgb]{ .859,  .859,  .859} \multicolumn{11}{c}{\texttt{Qwen2.5-3B}} \\
    ICL   & 95.17  & 73.42  & 80.40  & 59.01  & 77.01  & 42.89  & 70.28  & 62.19  & 68.31  & 69.85  \\
    CC    & 94.45  & 77.70  & 42.86  & 53.23  & 71.93  & 38.43  & 66.74  & 51.55  & 62.12  & 62.11  \\
    DC    & 95.33  & 82.42  & 69.40  & 56.96  & 71.40  & 40.34  & 70.67  & 50.52  & 69.03  & 67.34  \\
    ICC   & 94.62  & 81.88  & 77.35  & 58.41  & 77.37  & 42.27  & 73.67  & 63.03  & 68.51  & 70.79  \\
    SDC   & 94.84  & 81.82  & 78.24  & 52.49  & 68.71  & 43.00  & 74.18  & 65.47  & 69.63  & 69.82  \\
    ACC*   & 95.89  & 82.69  & 82.45  & 60.36  & 79.23  & 46.42  & 79.11  & 63.64  & 68.24  & \textbf{73.11}  \\ 
    \rowcolor[rgb]{ .859,  .859,  .859} \multicolumn{11}{c}{\texttt{Qwen2.5-7B}} \\
    ICL   & 95.38  & 84.42  & 79.26  & 74.44  & 83.87  & 49.37  & 78.03  & 69.47  & 76.75  & 76.78  \\
    CC    & 95.28  & 87.75  & 44.09  & 67.50  & 80.86  & 44.13  & 79.76  & 34.25  & 36.40  & 63.34  \\
    DC    & 95.99  & 85.25  & 68.61  & 78.90  & 82.61  & 48.38  & 69.90  & 60.96  & 78.85  & 74.38  \\
    ICC   & 95.61  & 84.46  & 80.07  & 78.25  & 83.44  & 48.13  & 81.79  & 67.98  & 77.22  & 77.44  \\
    SDC   & 95.60  & 84.71  & 76.36  & 70.85  & 73.61  & 47.07  & 80.78  & 67.38  & 75.64  & 74.67  \\
    ACC*   & 96.32  & 89.12  & 83.37  & 81.03  & 86.66  & 49.51  & 87.45  & 71.08  & 79.00  & \textbf{80.39}  \\ 
    \rowcolor[rgb]{ .859,  .859,  .859} \multicolumn{11}{c}{\texttt{Qwen3-14B}} \\
    ICL   & 94.99  & 88.38  & 89.28  & 89.59  & 85.41  & 53.97  & 84.10  & 71.40  & 78.73  & 81.76  \\
    CC    & 96.43  & 85.64  & 64.71  & 87.36  & 82.99  & 48.98  & 84.13  & 71.99  & 77.27  & 77.72  \\
    DC    & 92.39  & 87.92  & 72.24  & 87.90  & 84.01  & 53.53  & 74.98  & 72.24  & 79.74  & 78.33  \\
    ICC   & 95.66  & 85.64  & 86.04  & 90.37  & 85.95  & 53.26  & 83.79  & 72.24  & 78.71  & 81.30  \\
    SDC   & 93.94  & 84.63  & 83.98  & 89.30  & 78.66  & 54.34  & 84.58  & 70.32  & 73.55  & 79.26   \\
    ACC*  & 96.60  & 87.92  & 90.14  & 89.99  & 85.41  & 55.95  & 87.46  & 72.36  & 77.84  & \textbf{82.63}  \\
    
    \rowcolor[rgb]{ .859,  .859,  .859} \multicolumn{11}{c}{\texttt{GLM4-9B}} \\
    ICL   & 96.54  & 87.98  & 86.85  & 71.67  & 89.02  & 51.56  & 97.19  & 74.60  & 83.00  & 82.05  \\
    CC    & 96.21  & 90.93  & 83.42  & 73.51  & 84.62  & 52.49  & 69.29  & 47.37  & 61.18  & 73.22  \\
    DC    & 96.49  & 90.51  & 72.93  & 78.96  & 90.74  & 52.13  & 59.15  & 75.21  & 81.91  & 77.56  \\
    ICC   & 96.21  & 89.19  & 85.06  & 80.17  & 77.09  & 54.32  & 97.19  & 75.17  & 81.24  & 81.74  \\
    SDC   & 96.32  & 87.37  & 84.45  & 72.52  & 75.80  & 48.68  & 98.12  & 74.91  & 80.14  & 79.81  \\
    ACC*  & 96.76  & 90.67  & 89.08  & 81.95  & 89.35  & 54.66  & 98.12  & 75.93  & 83.49  & \textbf{84.45}  \\
    \bottomrule
    \end{tabular}%
    \caption{Comparison of cross-dataset results of different calibration methods on different LLMs. \textbf{Bold} indicates the best average result, and * indicates statistical significance under the Wilcoxon Signed-Rank Test (p<0.05).}
  \label{tab:r1}%
\end{table*}%

\section{Experiment} \label{sec:exp}

\subsection{Details} 

\noindent\textbf{Datasets.} We conduct experiments on the following nine commonly used calibration datasets: sst2~\cite{SocherPWCMNP13}, AGNews~\cite{ZhangZL15}, financial~\cite{MaloSKWT14}, Subj~\cite{PangL04} and TREC~\cite{HovyGHLR01}, natural language inference (ANLI~\cite{NieWDBWK20}, RTE~\cite{DaganGM05}), and toxicity detection (civil~\cite{BorkanDSTV19} and ethos~\cite{ETHOS2020}). For datasets with a validation set, the model is trained on the training set, the optimal model is determined on the validation set, and inference is performed on the test set. If no validation set is available, 10\% of the training set is randomly sampled to serve as the validation set.

\noindent\textbf{Models.} Three LLM families covering a range of 1B to 14B in scale are used for evaluation: \texttt{Llama3.2-1B}, \texttt{Llama3.2-3B}, \texttt{Qwen2.5-1.5B}, \texttt{Qwen2.5-3B}, \texttt{Qwen2.5-7B}, \texttt{Qwen3-14B}, and \texttt{GLM4-9B}. All LLMs are sourced from HuggingFace. For baselines, we compare several recent commonly used calibration methods, including CC~\cite{ZhaoWFK021}, DC~\cite{FeiHCB23}, ICC~\cite{JangJKJY24}, and SDC~\cite{WangL25}. All methods are evaluated on the aforementioned LLMs and datasets. 

\noindent\textbf{Settings.} For calibrator training, we use a learning rate of $1\times10^{-4}$, a hidden dimension of 128, and an attention dimension of 64, and train for 15 epochs. To handle variable sentence lengths, the window size $w$ is automatically set to $\left\lfloor \text{chunks} / 2 \right\rfloor$. The model achieving the best validation performance is selected for test-time calibration. During ICL, demonstrations are retrieved from the training set based on sentence embedding similarity computed using a sentence transformer\footnote{\url{https://huggingface.co/sentence-transformers/all-MiniLM-L6-v2}}. To mitigate label imbalance, the number of demonstrations is set to $K$ times the number of classes (e.g., $3K$ for 3-class NLI). For both ACC training and ICL inference, macro-F1 is used as the evaluation metric. Demonstration templates are provided in Appendix~\ref{app:detials}.

\subsection{Results} \label{sec:results}
According to the results in Table~\ref{tab:r1}, the ACC demonstrates the most robust and superior performance across various tasks and model sizes. Whether it's the \texttt{Llama} series, the \texttt{Qwen} series or \texttt{GLM}, this method consistently achieves the highest average scores across different datasets. Overall, the effectiveness of calibration strongly depends on task difficulty. For relatively simple tasks such as sst2, where models already achieve high baseline performance (typically above 90\%), the performance gains from calibration are marginal. Although the best calibration method (ACC) still yields slight improvements, the differences among calibration approaches are generally small (around 2\%–4\%), indicating that when models are close to the performance ceiling, sophisticated calibration strategies offer limited additional benefits. In contrast, calibration leads to substantial improvements on more challenging tasks such as ANLI. These tasks require stronger reasoning, domain adaptation, or robust learning under uncertainty, where models are more prone to overconfidence and unstable predictions. In such settings, calibration effectively adjusts confidence estimates and mitigates overfitting, thereby unlocking a larger portion of the model’s capacity and resulting in larger performance gains.

Moreover, different models exhibit distinct responses to calibration strategies. For example, ICC performs particularly well on the RTE task with \texttt{Qwen2.5-1.5B}, whereas DC demonstrates more stable performance across \texttt{Llama3.2} family. These observations suggest a model-specific compatibility between calibration strategies and underlying model architectures, highlighting the importance of adaptive calibration design. Additionally, overall performance improves as model scale increases, leading to lower prediction errors and consequently diminishing calibration gains, which may even result in negative improvements for some calibration methods. Nevertheless, even on the strongest model, \texttt{Qwen3-14B}, ACC still yields a nearly 1\% performance gain, further confirming the generality of the proposed approach.

\subsection{Analysis}

\begin{table}[h]
  \centering
  \small
  \setlength\tabcolsep{6pt}
  \renewcommand{\arraystretch}{0.4}
    \begin{tabular}{c|cc} \toprule
          & \multicolumn{1}{l}{\texttt{Llama-3.2-1B}} & \multicolumn{1}{l}{\texttt{Qwen-2.5-1.5B}} \\ \midrule
    ICL   & 52.87  & 67.30  \\
    ACC$_{-win}$ & 60.42\textcolor{red}{$_{\downarrow 1.82}$}  & 70.15\textcolor{red}{$_{\downarrow 1.26}$}  \\
    ACC$_{-conf}$ & 60.95\textcolor{red}{$_{\downarrow 1.29}$}  & 70.05\textcolor{red}{$_{\downarrow 1.36}$}  \\
    ACC$_{-cons}$ & 60.80\textcolor{red}{$_{\downarrow 1.44}$}  & 70.54\textcolor{red}{$_{\downarrow 0.87}$}  \\
    ACC$_{-tok}$ & 61.57\textcolor{red}{$_{\downarrow 0.67}$}  & 68.40\textcolor{red}{$_{\downarrow 3.01}$}  \\
    ACC$_{-att}$ & 60.55\textcolor{red}{$_{\downarrow 1.69}$}  & 70.39\textcolor{red}{$_{\downarrow 1.02}$}  \\
    ACC   & 62.24  & 71.41  \\ \bottomrule
    \end{tabular}%
    \caption{Ablation experiment results. For convenience, we report the average values across all datasets. Detailed numerical values can be found in Appendix~\ref{app:abl}.}
  \label{tab:abl}%
\end{table}%

\noindent\textbf{Ablation Study.} 
We present multiple variants of ACC to systematically analyze how different feature groups and architectural components contribute to calibration performance. Specifically, \underline{ACC${-win}$}, \underline{ACC${-conf}$}, and \underline{ACC${-cons}$} remove window-level structural features, distributional confidence features, and prediction consistency features from the calibration network input, respectively, thereby isolating the effect of each feature type. \underline{ACC${-tok}$} replaces chunk-based windowing with direct token-level window division, which eliminates the explicit modeling of chunk semantics and structural aggregation. In addition, \underline{ACC$_{-att}$} removes the cross-attention module and instead adopts a simple feature concatenation strategy to combine information inside and outside the window, disabling explicit interaction modeling between local and contextual features. Table~\ref{tab:abl} summarizes the average performance changes of different ablation variants across all datasets. While backbone models exhibit varying sensitivities to individual components, removing any feature group or architectural module consistently degrades performance. In particular, discarding window-level structural features or replacing chunk-based modeling with token-level windows leads to substantial drops, underscoring the importance of higher-level semantic and structural representations. Likewise, removing confidence- and consistency-related features weakens uncertainty estimation, resulting in less reliable calibration. Finally, eliminating cross-attention consistently harms performance, indicating that explicitly modeling cross-window interactions is more effective than simple feature concatenation. Overall, these results highlight that effective calibration relies on jointly leveraging structural, confidence, and consistency signals through chunk-based representations and their interactions.

\begin{figure}[h]
    \centering
    \includegraphics[width=1\linewidth]{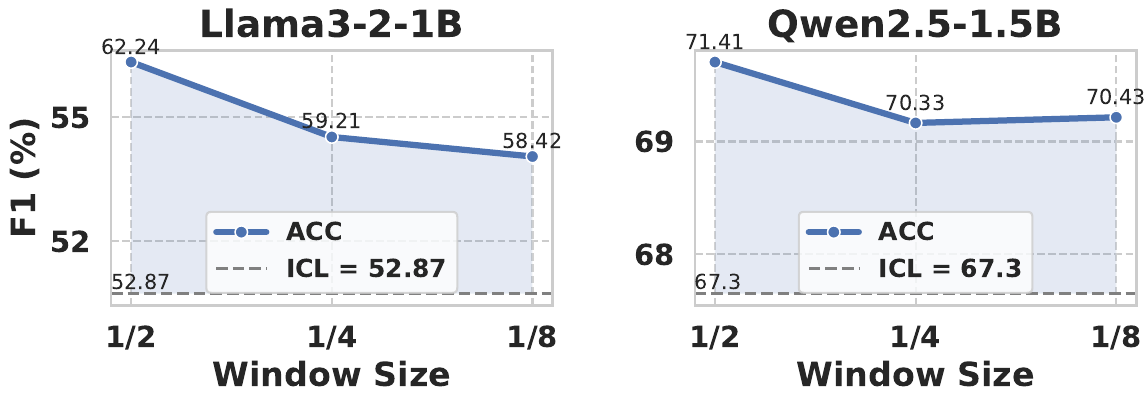}
    \caption{The impact of window size on ACC, more detailed results are provided in Appendix~\ref{app:w}. }
    \label{fig:w}
\end{figure}

\noindent\textbf{Impact of $w$.} Figure~\ref{fig:w} illustrates the impact of window size on ACC performance. As the maximum window length is progressively halved, a corresponding decline in performance is observed. Smaller window sizes imply a coarser granularity of text segmentation, which limits ACC’s ability to effectively model and adapt to diverse input variations, thereby resulting in degraded performance.

\begin{figure}[t]
    \centering
    \includegraphics[width=1\linewidth]{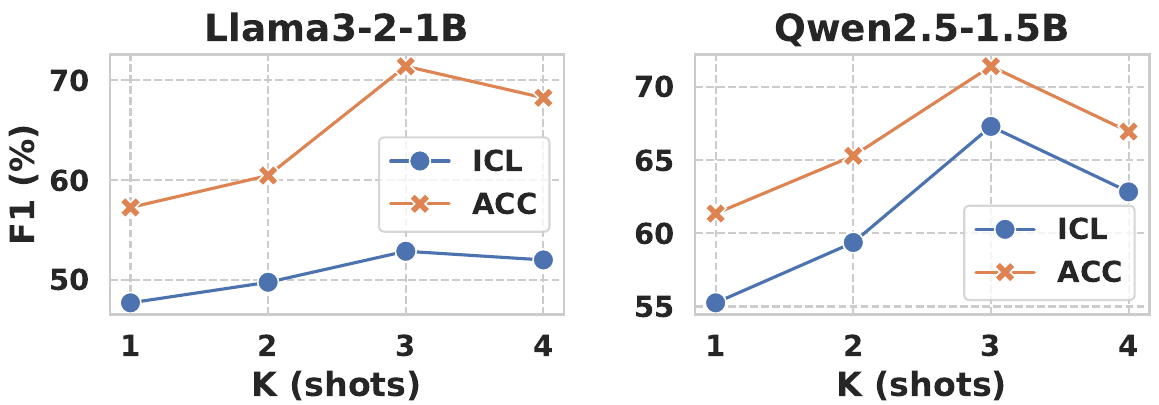}
    \caption{The performance variation as $K$ increases. Due to space limitations, we report only the mean results across all datasets. More detailed results are provided in Appendix~\ref{app:K}.}
    \label{fig:k}
\end{figure}

\noindent\textbf{Impact of $K$}
Figure~\ref{fig:k} illustrates the effect of different values of $K$ on ACC, in comparison with direct ICL. Both ICL and ACC exhibit similar trends: performance initially improves as $K$ increases, reaches a peak, and then gradually declines. Notably, ACC consistently achieves superior performance across all $K$ settings, indicating that the proposed method is robust to the choice of $K$ and generalizes well under varying demonstration sizes.

\begin{figure}[h]
    \centering
    \includegraphics[width=1\linewidth]{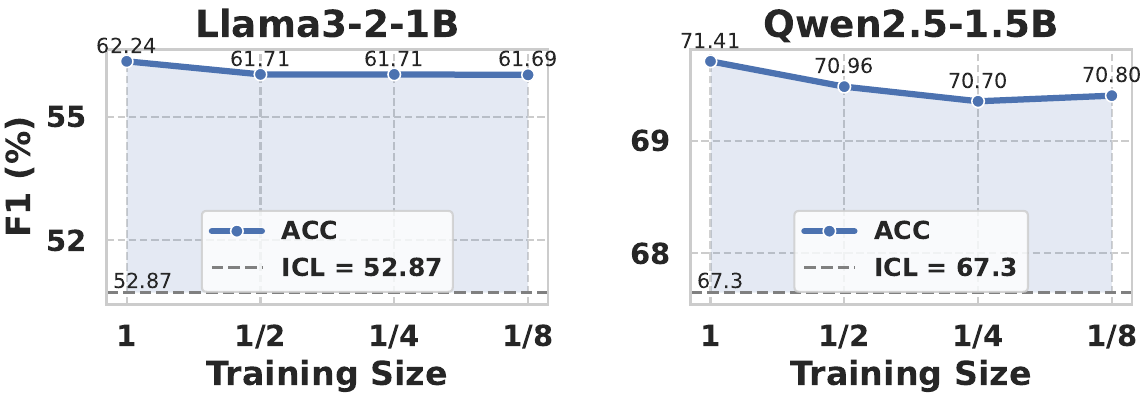}
    \caption{The impact of training size on ACC, more detailed results are provided in Appendix~\ref{app:size}. }
    \label{fig:size}
\end{figure}

\noindent\textbf{Impact of Training Size.} Since ACC requires sampling and evaluation over the full training set, we assess whether reducing training data can lower computational cost without substantially degrading performance. As shown in Figure~\ref{fig:size}, progressively halving the training set leads to only marginal performance drops, while ACC consistently outperforms ICL across all settings, demonstrating strong robustness and efficiency. Moreover, ACC is more sensitive to window size than to training set size, indicating that prioritizing multiple variations of the same sample is more beneficial than increasing the number of training instances.

\begin{figure}[h]
    \centering
    \includegraphics[width=1\linewidth]{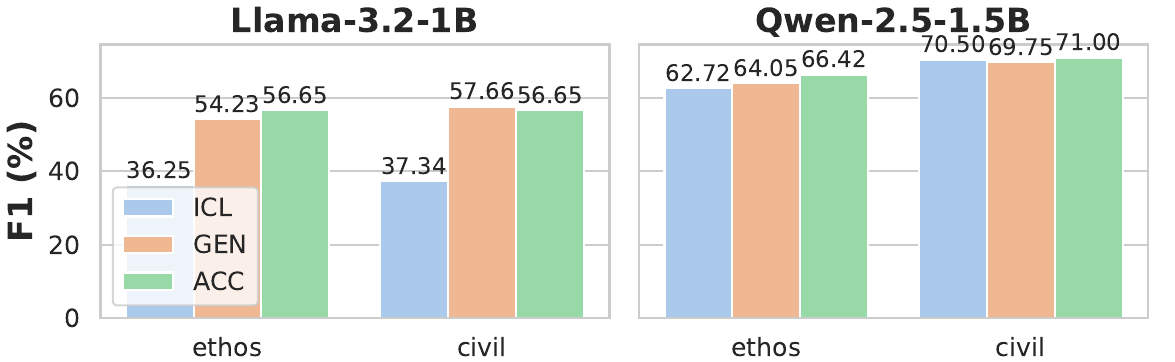}
    \caption{Evaluation of generalization performance (GEN) of ACC on toxicity detection tasks.}
    \label{fig:gen}
\end{figure}

\noindent\textbf{Generalizability.} Since ACC is trained on specific datasets, it is expected to generalize across related domains. We evaluate this property on two closely related toxicity detection tasks by varying the training and test datasets. As shown in Figure~\ref{fig:gen}, when built on the lower-performing \texttt{Llama-3.2-1B}, ACC exhibits strong cross-domain generalization, achieving over a 1\% performance gain when trained on ethos and evaluated on civil. In contrast, with the stronger \texttt{Qwen-2.5-1.5B} backbone, ACC shows limited generalization and even degrades when transferred to civil. Overall, these results suggest that ACC offers non-trivial cross-domain generalization, particularly in scenarios where target-domain data is unavailable.

\subsection{Visualization}
\begin{figure}[h]
    \centering
    \begin{subfigure}[t]{0.49\linewidth}
        \centering
        \includegraphics[width=\linewidth]{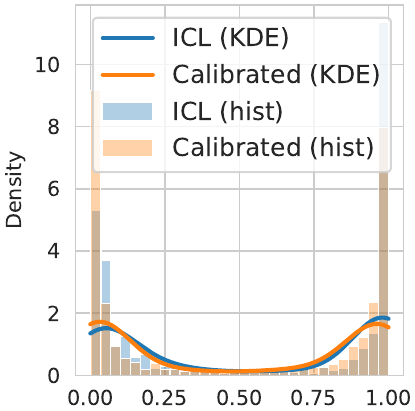}
        \caption{sst2.}
        \label{fig:kde_sst_qwen}
    \end{subfigure}
    \hfill
    \begin{subfigure}[t]{0.49\linewidth}
        \centering
        \includegraphics[width=\linewidth]{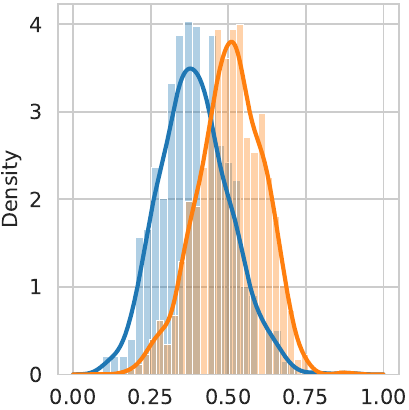}
        \caption{Subj.}
        \label{fig:kde_subj_qwen}
    \end{subfigure}
    \caption{The probability distribution for the corresponding class 0 and the KDE curve based on \texttt{Qwen2.5-1.5B}. More results are in Appendix~\ref{app:vis}. }
    \label{fig:kde}
\end{figure}

\noindent\textbf{Distribution Shift.}
A well-calibrated model should exhibit a discernible distributional adjustment, shifting predictions from a biased state toward a more unbiased one. To illustrate this effect, we visualize the probability density and corresponding kernel density estimation (KDE) curves~\cite{Silverman86} for class 0 in binary classification tasks, before and after calibration (Figure~\ref{fig:kde}). On sst2, where baseline performance is already strong, calibration induces only a slight rightward shift and mild concentration, reflecting limited room for improvement and a fine-tuning effect. In contrast, on Subj, the ICL distribution is left-skewed and highly dispersed, indicating systematic underconfidence and instability. Calibration substantially shifts the distribution rightward while making it more concentrated and symmetric, effectively correcting confidence bias. These results highlight that calibration is not a uniform rescaling operation but an adaptive process that adjusts prediction distributions according to task characteristics.

\begin{figure}[h]
    \centering
    \begin{subfigure}[t]{0.9\linewidth}
        \centering
        \includegraphics[width=\linewidth]{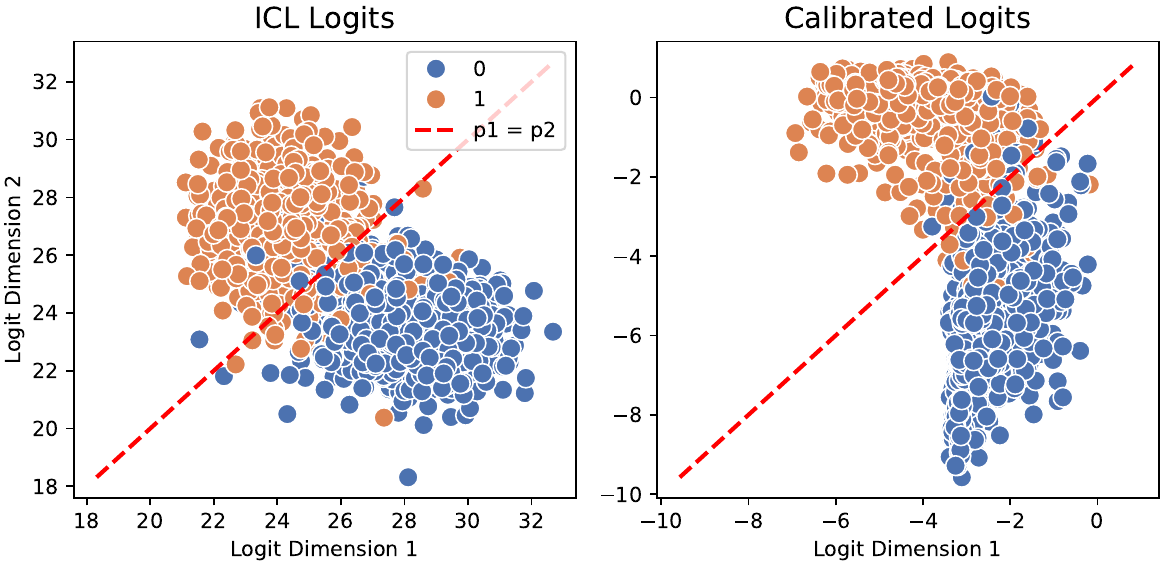}
        \caption{sst2.}
        \label{fig:sst_qwen}
    \end{subfigure}
    
    \begin{subfigure}[t]{0.9\linewidth}
        \centering
        \includegraphics[width=\linewidth]{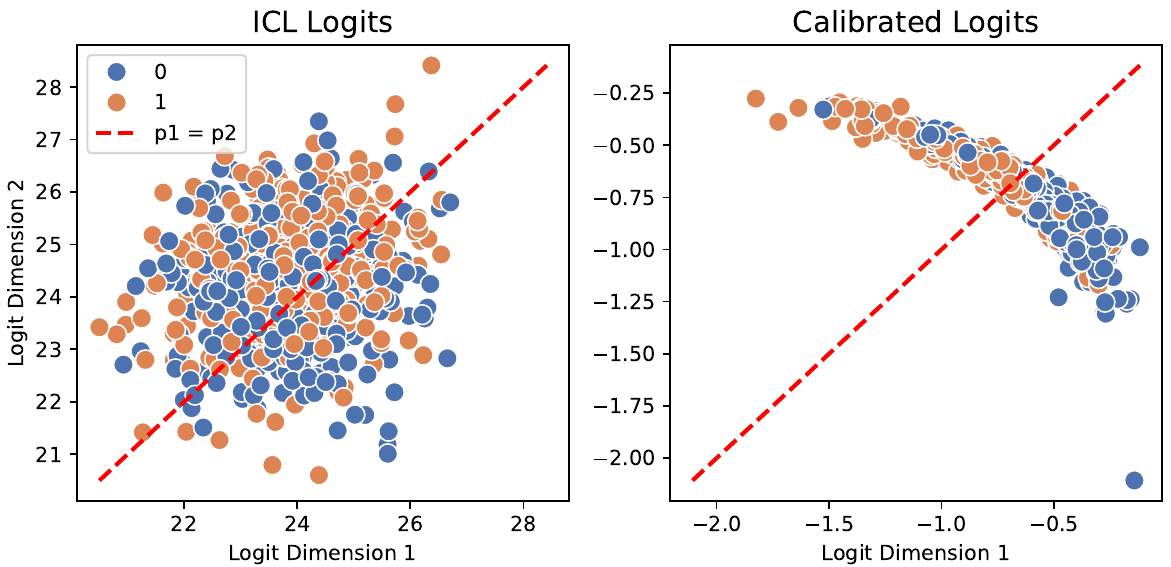}
        \caption{Subj.}
        \label{fig:subj_qwen}
    \end{subfigure}
    \caption{Changes in two-dimensional logits before and after calibration under the same decision boundary based on \texttt{Qwen2.5-1.5B}. More visualization results across more datasets and models are in Appendix~\ref{app:vis}.}
    \label{fig:decision}
\end{figure}

\noindent\textbf{Decision Boundary Shift.} Ideally, calibration should transform the decision boundary from linear to non-linear~\cite{ZhouWPMCHR24}. However, due to the opaque nature of non-linear transformations learned by neural networks, it is difficult to directly visualize this transition within the same logit space. As a practical compromise, we fix the decision boundary ($p_1 = p_2$) and visualize how logits produced by the original ICL model and the calibrated model are redistributed in a two-dimensional space. We focus on binary classification tasks (sst2 and Subj), where the decision boundary naturally corresponds to $p_1 = p_2$. As shown in Figure~\ref{fig:decision}, calibration induces a substantial geometric transformation of the logit space. In the base model, logits from different classes form approximately convex, linearly separable clusters, whose structure can be well approximated by an affine geometry aligned with the diagonal. In contrast, calibrated logits no longer follow a simple linear or elliptical pattern; instead, samples are organized along curved, non-convex manifolds, yielding a distinctly non-linear structure. This redistribution suggests that calibration goes beyond logit rescaling, actively reshaping the representation geometry and enforcing non-linear evidence aggregation. Such behavior supports Lemma~\ref{lemm:1} and indicates that effective calibration enhances confidence estimation by restructuring decision-relevant representations.

\section{Conclusion}
This paper proposes an adaptive calibration strategy, ACC, to correct the prediction results of ICL. By modeling the calibration process with a neural network, which learns the discrepancy between the sampled distribution within a limited window and the standard distribution, it extends the boundaries of existing approaches. The effectiveness of ACC is validated both theoretically and experimentally. 

\section{Acknowledgments}
This work is supported by the National Natural Science Foundation of China (NSFC): “Research on Understanding Ancient Characters Based on Multimodal Large Models” (Grant No. 62476111), the Scientific Research Project of the Education Department of Jilin Province (Grant No. JJKH20261299KJ), the Industry University Research Innovation Fund of the Ministry of Education project "Research and Application of an Integrated Teaching Model for Human centered Artificial Intelligence" (Grant No. 2022XF017).
\bibliography{aaai2027}

\clearpage
\appendix

\section{Proofs} \label{app:proof}

Proof of Theorem~\ref{thm:1}. 
\begin{proof}
Let $\hat{P}_m$ denote $M$ sampled probability vectors from the ICL distribution and $p \in \hat{P}_m$. By training a nonlinear black-box neural network with the results of $M$ samples, a calibrator $f_{\mathrm{nonlin}}$ is obtained by optimizing the following Brier Score:
$$
\frac{1}{M}\sum_{m=1}^M||f_{\mathrm{nonlin}}(\hat{P}_m)-P^*||_2^2.
$$
According to the Universal Approximation Theorem~\cite{Hornik1991}, nonlinear functions can approximate any continuous mapping on a compact domain. Therefore, when the number of training samples is sufficiently large and the model capacity is high enough, the fitting error of the nonlinear calibrator becomes negligible. Even when the input prompt is fixed, the ICL model outputs $\hat{P}_m$ are random due to stochastic decoding strategies such as temperature sampling, top-$k$, or top-$p$ sampling. Therefore, each sampled probability vector can be written as
$$
\hat{P}_m = p + \epsilon_m, \quad \mathbb{E}[\epsilon_m] = 0, \quad \mathrm{Var}(\epsilon_m) = \sigma^2,
$$
where $p = \mathbb{E}[\hat{P}]$ is the expected ICL probability and $\epsilon_m$ represents the sampling noise. As a result, even a nonlinear calibration function that perfectly fits the training samples will have an expected Brier score dominated by the sampling variance 
$$\mathrm{Err}(f_{\mathrm{nonlin}}) \approx \frac{\sigma^2}{M}.$$

Then, for the linear calibration function $f_{\mathrm{lin}} = WP + b$, the expected error can be decomposed as 
$$\mathrm{Err}(f_{\mathrm{lin}}) = \underbrace{\frac{\sigma^2}{M}}_{\text{sampling variance}} + \underbrace{r_{\mathrm{lin}}^2}_{\text{linear fitting residual}},$$
where $r_{\mathrm{lin}}^2 = \big\|\mathbb{E}[\hat{P}] - W^*P - b^*\big\|_2^2 > 0$ represents the irreducible error due to the linear function's inability to perfectly fit the potentially nonlinear mapping $p \mapsto P^*$. Here $W^*$ and $b^*$ denote the optimal linear parameters. Comparing the two errors, we have
$$
\mathrm{Err}(f_{\mathrm{nonlin}}) \approx \frac{\sigma^2}{M} < \frac{\sigma^2}{M} + r_{\mathrm{lin}}^2 = \mathrm{Err}(f_{\mathrm{lin}}),
$$
which demonstrates that the nonlinear calibration function achieves a strictly tighter expected error upper bound than the linear $WP+b$ calibration. 
\end{proof}

Regarding the discussion of Lemma~\ref{lemm:1}. Numerous works have already discussed the decision boundaries of nonlinear neural networks~\cite{AlfarraBHGG23}, so we do not provide excessive proofs here, only the following brief discussion.
\begin{proof}
Nonlinear calibration functions $f_{\mathrm{nonlin}}$ can flexibly adapt to the underlying distribution of ICL probability vectors, forming smooth and curved decision boundaries. In contrast, linear calibration $f_{\mathrm{lin}}(p) = WP + b$ can only produce rigid hyperplane boundaries. This flexibility allows $f_{\mathrm{nonlin}}$ to better align with the true label regions, reducing misclassification near complex boundaries, and thus yields more effective decision boundaries than $f_{\mathrm{lin}}$. 
\end{proof}

\section{More Details} \label{app:detials}
\begin{figure*}[h]
    \centering
    \includegraphics[width=0.88\linewidth]{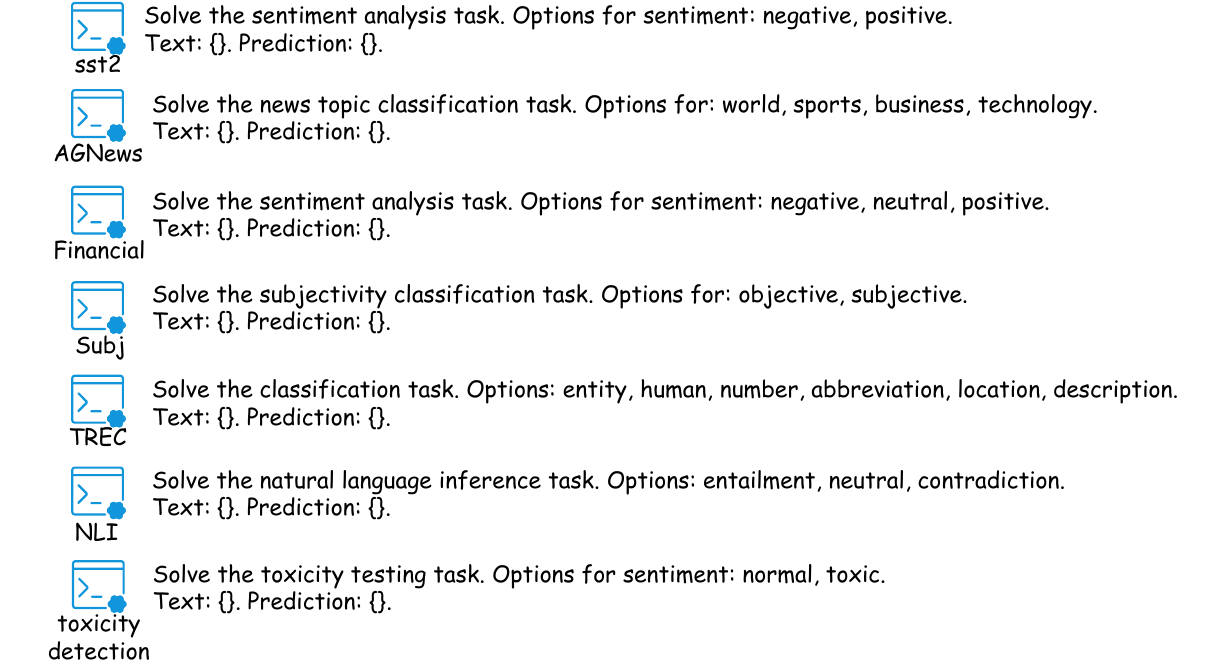}
    \caption{Prompt settings for different tasks.}
    \label{fig:prompts}
\end{figure*}
Figure~\ref{fig:prompts} illustrates prompts for different tasks. 

\section{Detailed Experimental Results}  \label{app:results}

\subsection{Impact of $w$} \label{app:w}
\begin{table*}[t]
  \centering
    \small
  \setlength\tabcolsep{6pt}
  \renewcommand{\arraystretch}{0.3}
    \begin{tabular}{c|c|cccccccc|c}  \toprule
         $w$ & sst2  & AGNews & financial  & Subj  & TREC  & ANLI  & RTE   & civil  & ethos  & \multicolumn{1}{l}{Average} \\  \midrule
    \rowcolor[rgb]{ .859,  .859,  .859} \multicolumn{11}{c}{\texttt{Llama3.2-1B}} \\
    1/2   & 92.46  & 84.77  & 70.87  & 46.14  & 56.42  & 36.66  & 54.42  & 56.65  & 61.73  & 62.24  \\
    1/4   & 91.73  & 83.66  & 65.10  & 46.01  & 56.68  & 34.21  & 38.61  & 56.17  & 60.75  & 59.21  \\
    1/8   & 91.83  & 83.55  & 63.94  & 45.94  & 56.68  & 34.04  & 33.74  & 56.17  & 58.30  & 58.42  \\
    \rowcolor[rgb]{ .859,  .859,  .859} \multicolumn{11}{c}{\texttt{Qwen2.5-1.5B}} \\
    1/2   & 95.66  & 83.98  & 65.60  & 70.21  & 71.39  & 39.39  & 79.04  & 66.42  & 71.00  & 71.41  \\
    1/4   & 95.39  & 83.06  & 64.80  & 69.92  & 67.97  & 37.94  & 78.07  & 65.07  & 70.75  & 70.33  \\
    1/8   & 95.33  & 82.91  & 65.02  & 69.95  & 67.97  & 38.88  & 78.07  & 64.95  & 70.75  & 70.43  \\ \bottomrule
    \end{tabular}%
    \caption{The detailed performance variations of each dataset under different window sizes.}
  \label{tab:app_w}%
\end{table*}%
Table~\ref{tab:app_w} provides a systematic analysis of how different context window sizes $w$ affect model performance, revealing clear and consistent trends. Overall, as the window size decreases from $1/2$ to $1/8$, both models exhibit varying degrees of performance degradation across most datasets, indicating that larger context windows generally contribute to better predictive performance. Specifically, \texttt{Llama3.2-1B} is more sensitive to window size, with its average performance dropping markedly from 62.24 to 58.42; this decline is particularly pronounced on tasks such as RTE and financial. In contrast, \texttt{Qwen2.5-1.5B} demonstrates stronger robustness, with relatively minor fluctuations in average performance across different window settings, consistently maintaining an overall level around 70\%.

From a task-level perspective, sentiment classification and topic classification tasks (e.g., sst2 and AGNews) are relatively insensitive to changes in window size, whereas reasoning-oriented and low-resource tasks (e.g., RTE and ANLI) rely more heavily on larger context windows. These results indicate that context window size is a critical factor influencing ICL calibration performance, while different models exhibit substantially different sensitivities to this factor.

\subsection{Impact of $K$} \label{app:K}
\begin{table*}[t]
  \centering
    \small
  \setlength\tabcolsep{6pt}
  \renewcommand{\arraystretch}{0.3}
    \begin{tabular}{c|c|ccccccccc|c} \toprule
      & & sst2  & AGNews & financial  & Subj  & TREC  & ANLI  & RTE   & civil  & ethos  & \multicolumn{1}{l}{Average} \\ \midrule
    \rowcolor[rgb]{ .859,  .859,  .859} \multicolumn{12}{c}{\texttt{Llama3.2-1B}} \\
    \multicolumn{1}{c}{\multirow{4}[4]{*}{ICL}} & K=1   & 90.13  & 71.78  & 58.94  & 34.72  & 43.25  & 16.90  & 32.91  & 41.39  & 39.26  & 47.70  \\
          & K=2   & 89.14  & 78.83  & 65.70  & 46.11  & 45.07  & 17.03  & 33.05  & 37.25  & 35.66  & 49.76  \\
          & K=3   & 89.86  & 82.83  & 66.99  & 44.47  & 53.59  & 30.87  & 33.59  & 37.34  & 36.25  & 52.87  \\
          & K=4   & 90.60  & 75.04  & 69.92  & 38.04  & 58.57  & 28.16  & 33.05  & 37.30  & 37.30  & 52.00  \\  \midrule
    \multicolumn{1}{c}{\multirow{4}[4]{*}{ACC}} & K=1   & 90.06  & 75.33  & 60.54  & 34.05  & 45.11  & 33.93  & 53.85  & 57.63  & 64.86  & 57.26  \\
          & K=2   & 91.69  & 81.70  & 66.64  & 49.01  & 49.47  & 33.12  & 53.44  & 57.70  & 61.35  & 60.46  \\
          & K=3   & 95.66  & 83.98  & 65.60  & 70.21  & 71.39  & 39.39  & 79.04  & 66.42  & 71.00  & 71.41  \\
          & K=4   & 92.90  & 85.90  & 68.83  & 68.58  & 70.36  & 38.08  & 61.28  & 63.79  & 64.49  & 68.25  \\ \midrule
    \rowcolor[rgb]{ .859,  .859,  .859} \multicolumn{12}{c}{\texttt{Qwen2.5-1.5B}} \\
    \multicolumn{1}{c}{\multirow{4}[4]{*}{ICL}} & K=1   & 92.78  & 66.76  & 51.72  & 44.75  & 39.68  & 25.58  & 42.60  & 62.46  & 70.93  & 55.25  \\
          & K=2   & 94.00  & 72.26  & 61.46  & 49.50  & 54.31  & 25.83  & 40.80  & 64.18  & 71.98  & 59.37  \\
          & K=3   & 94.94  & 80.79  & 63.22  & 53.93  & 64.65  & 37.57  & 77.43  & 62.72  & 70.45  & 67.30  \\
          & K=4   & 95.66  & 68.98  & 66.92  & 56.99  & 66.06  & 25.04  & 42.99  & 71.40  & 71.40  & 62.83  \\ \midrule
    \multicolumn{1}{c}{\multirow{4}[4]{*}{ACC}} & K=1   & 94.84  & 77.45  & 52.57  & 55.10  & 53.84  & 35.15  & 49.85  & 63.64  & 69.75  & 61.35  \\
          & K=2   & 95.11  & 79.12  & 61.85  & 63.15  & 61.53  & 39.30  & 50.95  & 64.62  & 72.00  & 65.29  \\
          & K=3   & 95.66  & 83.98  & 65.60  & 70.21  & 71.39  & 39.39  & 79.04  & 66.42  & 71.00  & 71.41  \\
          & K=4   & 95.50  & 68.84  & 68.45  & 69.03  & 72.62  & 26.78  & 54.66  & 73.49  & 73.21  & 66.95  \\ \bottomrule
    \end{tabular}%
    \caption{The detailed performance variations across different datasets under different $K$ values.}
  \label{tab:app_k}%
\end{table*}%
Table~\ref{tab:app_k} Treports the performance of each dataset under both ICL and ACC. A general trend is that performance peaks at $K$ = 3, with a few exceptions, such as TREC and civil on \texttt{Qwen2.5-1.5B}. However, these exceptions do not overturn the overall decline in the averaged performance, since some datasets are highly sensitive to the number of demonstrations and may exhibit sharp performance drops, as observed on AGNews.

\subsection{Impact of train size} \label{app:size}
\begin{table*}[t]
  \centering
    \small
  \setlength\tabcolsep{6pt}
  \renewcommand{\arraystretch}{0.3}
    \begin{tabular}{ccccccccccc}  \toprule
    train size  & sst2  & AGNews & financial  & Subj  & TREC  & ANLI  & RTE   & civil  & ethos  & \multicolumn{1}{l}{Average} \\  \midrule
    \rowcolor[rgb]{ .859,  .859,  .859} \multicolumn{11}{c}{Llama3.2-1B} \\
    1     & 92.46  & 84.77  & 70.87  & 46.14  & 56.42  & 36.66  & 54.42  & 56.65  & 61.73  & 62.24  \\
    1/2   & 92.45  & 84.51  & 71.33  & 47.15  & 56.34  & 36.33  & 48.12  & 57.88  & 61.24  & 61.71  \\
    1/4   & 93.23  & 84.24  & 71.26  & 47.17  & 56.20  & 36.45  & 48.12  & 57.73  & 60.95  & 61.71  \\
    1/8   & 93.18  & 84.15  & 71.25  & 47.17  & 56.48  & 36.36  & 48.12  & 57.80  & 60.68  & 61.69  \\  \midrule
    \rowcolor[rgb]{ .859,  .859,  .859} \multicolumn{11}{c}{Qwen2.5-1.5B} \\
    1     & 95.66  & 83.98  & 65.60  & 70.21  & 71.39  & 39.39  & 79.04  & 66.42  & 71.00  & 71.41  \\
    1/2   & 95.77  & 83.59  & 65.64  & 70.86  & 68.23  & 38.88  & 79.03  & 65.16  & 71.50  & 70.96  \\
    1/4   & 95.61  & 83.62  & 65.43  & 70.09  & 68.87  & 38.75  & 78.71  & 64.23  & 70.98  & 70.70  \\
    1/8   & 95.72  & 83.49  & 65.48  & 70.75  & 68.64  & 38.79  & 78.43  & 64.37  & 71.50  & 70.80  \\ \bottomrule
    \end{tabular}%
    \caption{The detailed performance variations of each dataset under different training data sizes.}
  \label{tab:app_size}%
\end{table*}%
The table presents the specific impact of training data size on ACC. With $K$ fixed, reducing the training dataset to one-eighth of its original size leads to at most a performance drop of no more than 1\%. Although certain datasets, such as TREC, are highly sensitive to the amount of training data, overall most datasets are only marginally affected. This demonstrates that ACC can effectively operate with substantially less training data in exchange for more efficient preprocessing.

\subsection{Detailed Results of Ablation Study}   \label{app:abl}
\begin{table*}[h]
  \centering
   \small
  \setlength\tabcolsep{6pt}
  \renewcommand{\arraystretch}{0.3}
    \begin{tabular}{ccccccccccc}  \toprule
          & sst2  & AGNews & financial  & Subj  & TREC  & ANLI  & RTE   & civil  & ethos  & \multicolumn{1}{l}{Average} \\ 
    \rowcolor[rgb]{ .859,  .859,  .859} \multicolumn{11}{c}{\texttt{Llama3.2-1B}} \\
    ACC$_{-win}$ & 89.94  & 84.86  & 70.53  & 43.86  & 56.19  & 33.51  & 47.44  & 56.22  & 61.24  & 60.42  \\
    ACC$_{-conf}$ & 91.84  & 83.82  & 69.95  & 45.93  & 55.78  & 35.49  & 48.12  & 56.49  & 61.16  & 60.95  \\
    ACC$_{-cons}$ & 92.34  & 83.86  & 70.35  & 46.14  & 55.88  & 33.34  & 48.12  & 56.03  & 61.16  & 60.80  \\
    ACC$_{-tok}$ & 92.14  & 83.76  & 69.61  & 52.51  & 56.15  & 31.90  & 47.80  & 56.24  & 64.03  & 61.57  \\
    ACC$_{-att}$ & 91.85  & 83.91  & 69.89  & 46.06  & 56.19  & 35.47  & 48.12  & 56.03  & 57.46  & 60.55  \\
    ACC   & 92.46  & 84.77  & 70.87  & 46.14  & 56.42  & 36.66  & 54.42  & 56.65  & 61.73  & 62.24  \\
    \rowcolor[rgb]{ .859,  .859,  .859} \multicolumn{11}{c}{\texttt{Qwen2.5-1.5B}} \\  \midrule
    ACC$_{-win}$ & 95.22  & 83.80  & 69.39  & 66.77  & 67.70  & 38.36  & 75.93  & 63.67  & 70.50  & 70.15  \\
    ACC$_{-conf}$ & 95.50  & 82.37  & 65.19  & 69.51  & 66.59  & 38.40  & 78.43  & 64.20  & 70.25  & 70.05  \\
    ACC$_{-cons}$ & 95.39  & 83.14  & 65.19  & 70.75  & 67.72  & 38.25  & 78.07  & 65.69  & 70.65  & 70.54  \\
    ACC$_{-tok}$ & 95.22  & 82.62  & 63.90  & 52.85  & 68.67  & 38.88  & 77.67  & 64.83  & 71.00  & 68.40  \\
    ACC$_{-att}$ & 95.50  & 82.90  & 64.75  & 70.09  & 67.35  & 38.41  & 78.42  & 66.05  & 70.00  & 70.39  \\
    ACC   & 95.66  & 83.98  & 65.60  & 70.21  & 71.39  & 39.39  & 79.04  & 66.42  & 71.00  & 71.41  \\  \bottomrule
    \end{tabular}%
    \caption{Detailed results of the ablation studies on \texttt{Llama3.2-1B} and \texttt{Qwen2.5-1.5B}}
  \label{tab:abl_more}%
\end{table*}%
The ablation results demonstrate that each component and feature contributes consistently to the overall performance of ACC across different models and tasks. For both \texttt{Llama3.2-1B} and \texttt{Qwen2.5-1.5B}, the full ACC model achieves the highest or near-highest average performance, while removing any individual feature or structural component leads to varying degrees of performance degradation across most tasks, confirming the necessity of each design choice. In particular, removing window-level structural features (ACC${-win}$) or replacing chunk-based windowing with token-level partitioning (ACC${-tok}$) results in more pronounced performance drops, especially on structure- and semantics-sensitive tasks such as Subj and RTE, highlighting the importance of high-level semantic aggregation. In contrast, removing confidence-related features, consistency features, or the cross-attention mechanism leads to more moderate yet consistent declines, indicating that these components play complementary roles in improving calibration stability and generalization. Overall, these ablation results further validate the rationality of ACC’s architectural design and underscore the importance of the synergistic interaction among its components for achieving robust calibration performance.

\section{More Visualization Results} \label{app:vis}

\begin{figure*}[h]
    \centering
    \begin{subfigure}[t]{0.24\linewidth}
        \centering
        \includegraphics[width=\linewidth]{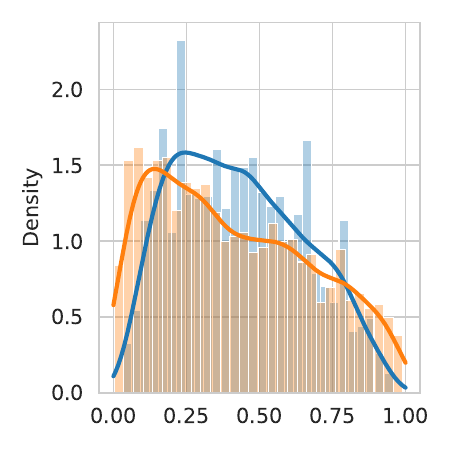}
        \caption{civil on \texttt{Qwen-2.5-1.5B}.}
        \label{fig:kde_civil_qwen}
    \end{subfigure}
    \begin{subfigure}[t]{0.24\linewidth}
        \centering
        \includegraphics[width=\linewidth]{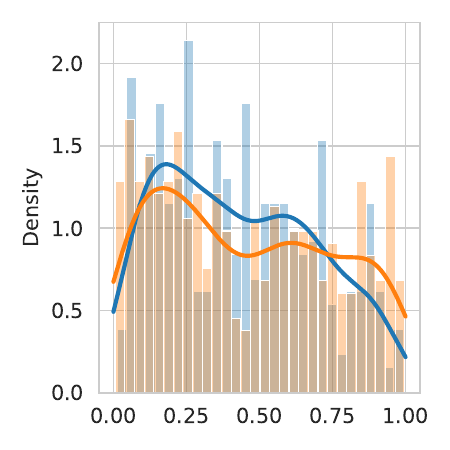}
        \caption{ethos on \texttt{Qwen-2.5-1.5B}.}
        \label{fig:kde_ethos_qwen}
    \end{subfigure}
    \begin{subfigure}[t]{0.24\linewidth}
        \centering
        \includegraphics[width=\linewidth]{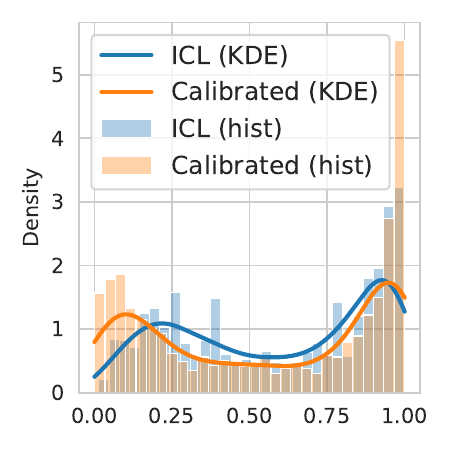}
        \caption{sst2 on \texttt{Llama-3.2-1B}.}
        \label{fig:kde_sst2_llama}
    \end{subfigure}
    \begin{subfigure}[t]{0.24\linewidth}
        \centering
        \includegraphics[width=\linewidth]{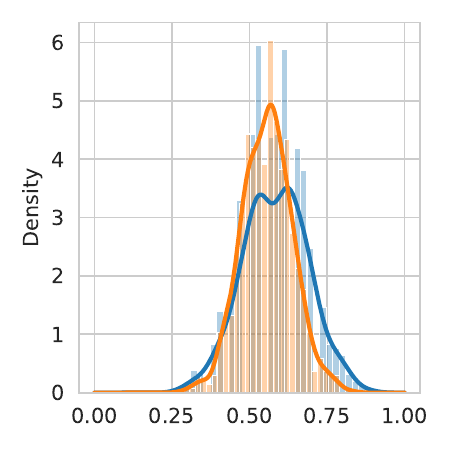}
        \caption{Subj on \texttt{Llama-3.2-1B}.}
        \label{fig:kde_subj_llama}
    \end{subfigure}
    
    \begin{subfigure}[t]{0.24\linewidth}
        \centering
        \includegraphics[width=\linewidth]{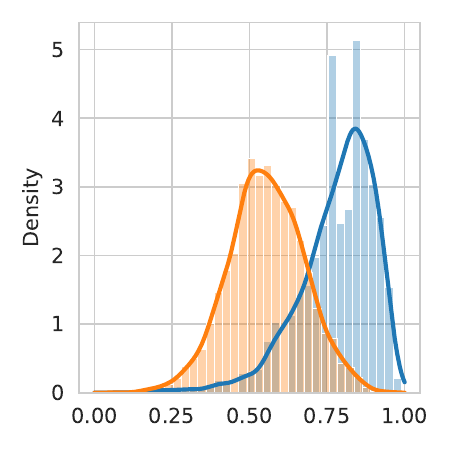}
        \caption{civil on \texttt{Llama-3.2-1B}.}
        \label{fig:kde_civil_llama}
    \end{subfigure}
    \begin{subfigure}[t]{0.24\linewidth}
        \centering
        \includegraphics[width=\linewidth]{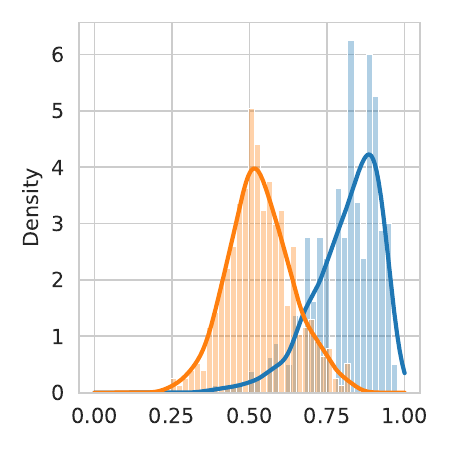}
        \caption{ethos on \texttt{Llama-3.2-1B}.}
        \label{fig:kde_ethos_llama}
    \end{subfigure}
    \caption{More probability distribution for the corresponding class 0 and the KDE curve.}
    \label{fig:kde2}
\end{figure*}

\begin{figure*}[h]
    \centering
    \begin{subfigure}[t]{0.49\linewidth}
        \centering
        \includegraphics[width=\linewidth]{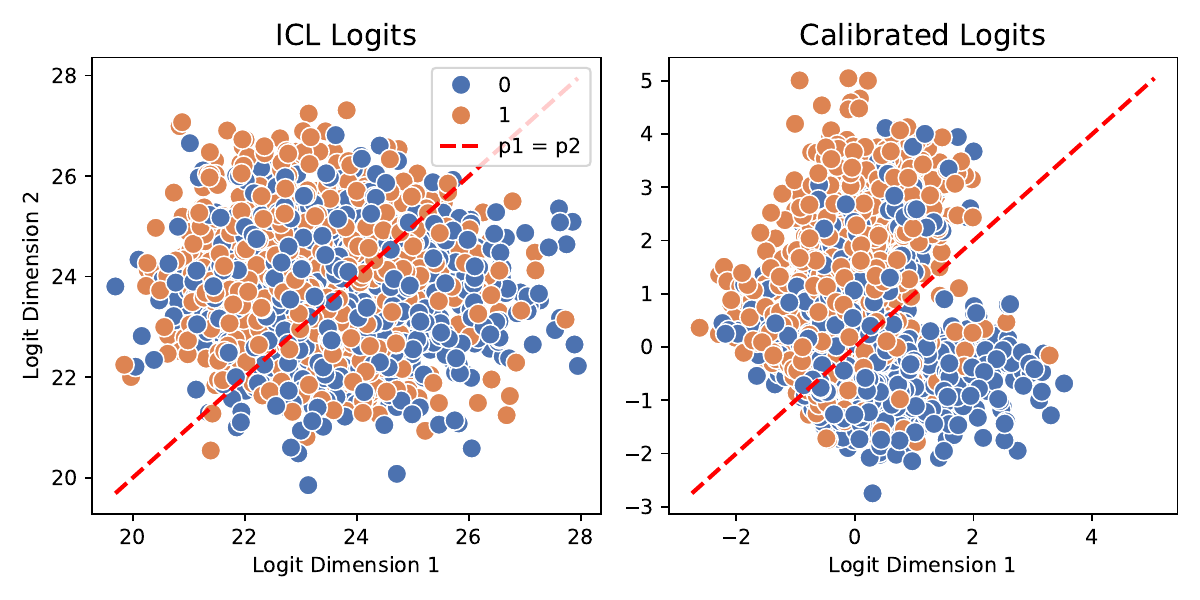}
        \caption{civil on \texttt{Qwen-2.5-1.5B}.}
        \label{fig:civil_qwen}
    \end{subfigure}
    \hfill
    \begin{subfigure}[t]{0.49\linewidth}
        \centering
        \includegraphics[width=\linewidth]{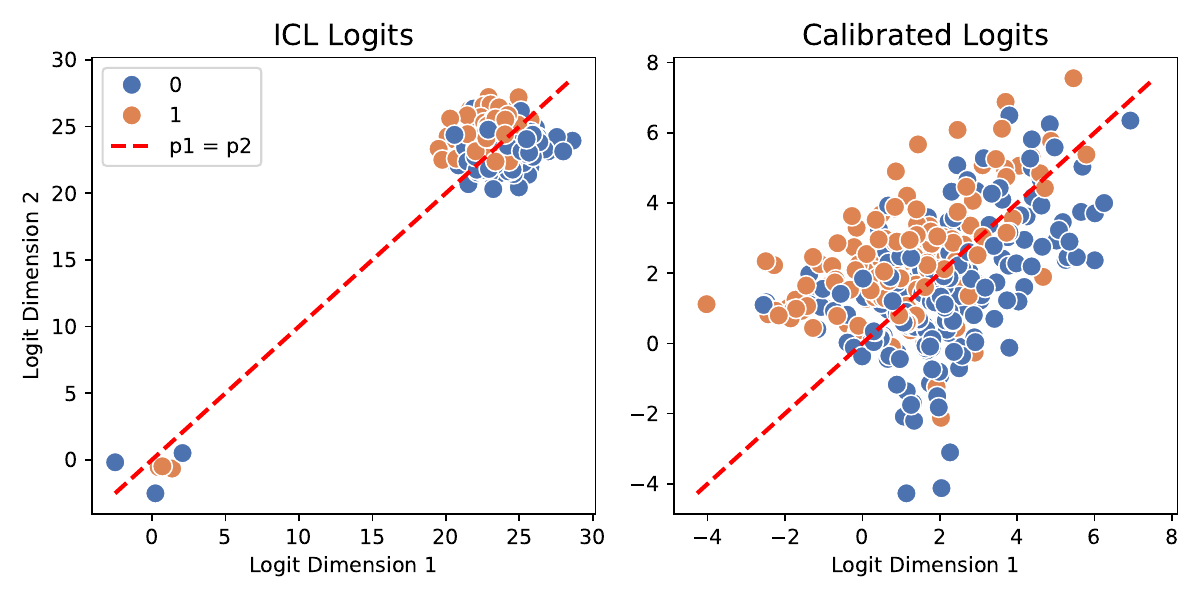}
        \caption{ethos on \texttt{Qwen-2.5-1.5B}.}
        \label{fig:ethos_qwen}
    \end{subfigure}

    \begin{subfigure}[t]{0.49\linewidth}
        \centering
        \includegraphics[width=\linewidth]{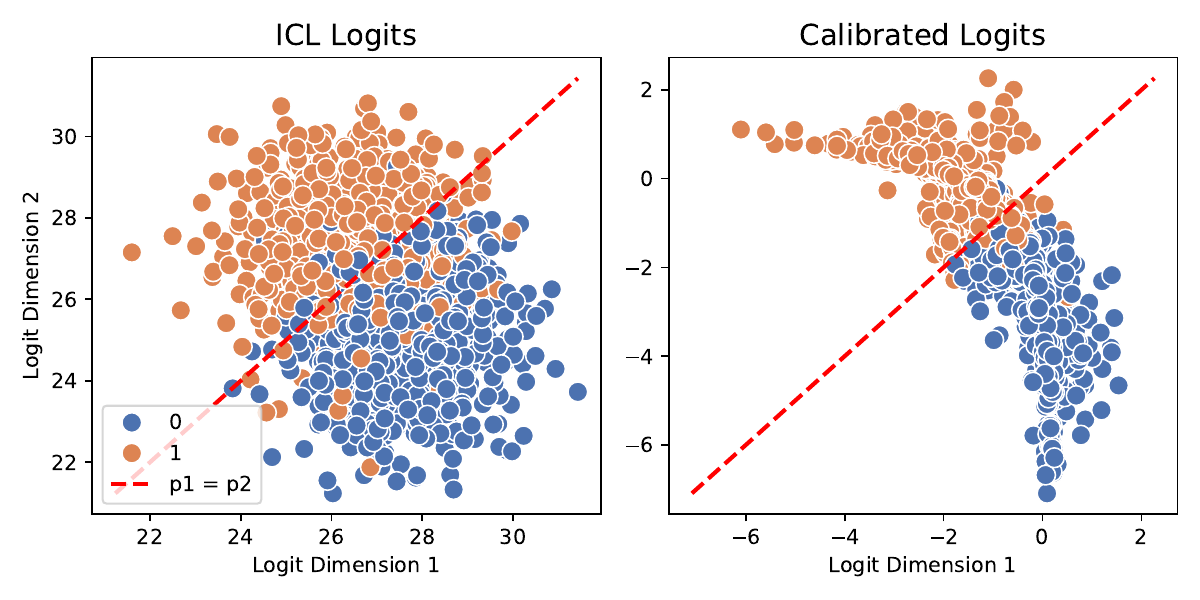}
        \caption{sst2 on \texttt{Llama-3.2-1B}.}
        \label{fig:sst2_llama}
    \end{subfigure}
    \hfill
    \begin{subfigure}[t]{0.49\linewidth}
        \centering
        \includegraphics[width=\linewidth]{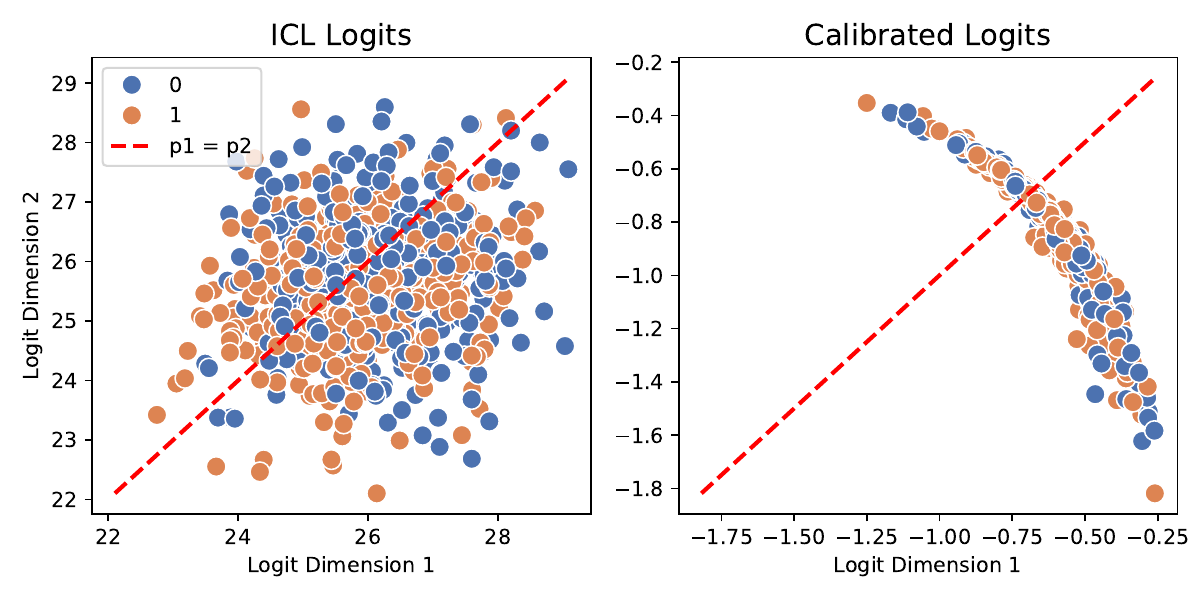}
        \caption{Subj on \texttt{Llama-3.2-1B}.}
        \label{fig:subj_llama}
    \end{subfigure}
    
    \begin{subfigure}[t]{0.49\linewidth}
        \centering
        \includegraphics[width=\linewidth]{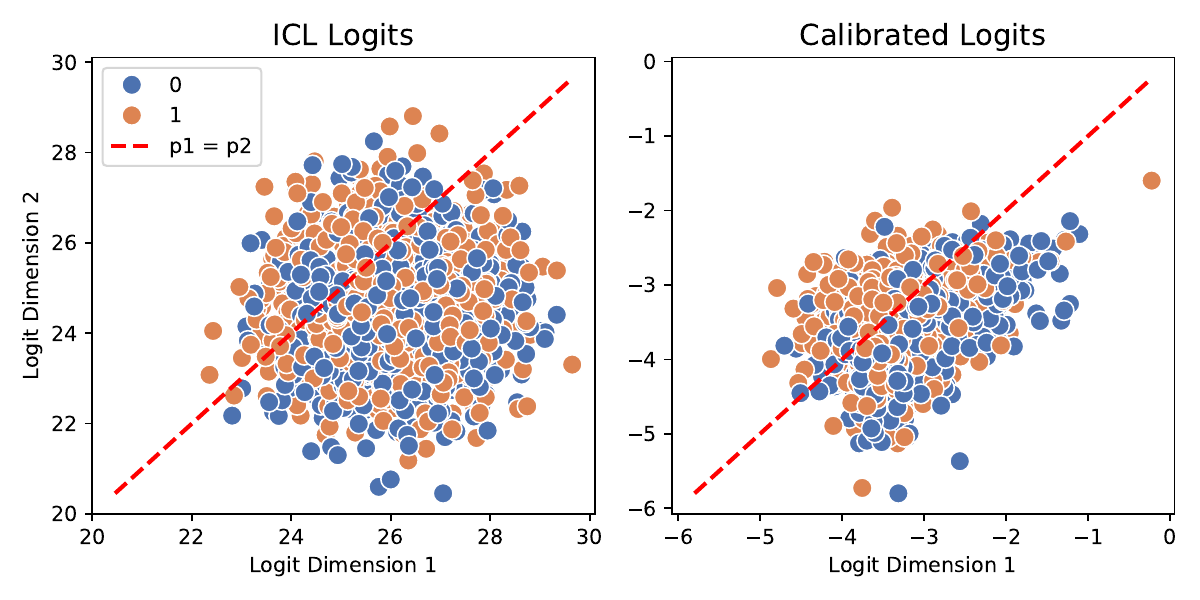}
        \caption{civil on \texttt{Llama-3.2-1B}.}
        \label{fig:civil_llama}
    \end{subfigure}
    \hfill
    \begin{subfigure}[t]{0.49\linewidth}
        \centering
        \includegraphics[width=\linewidth]{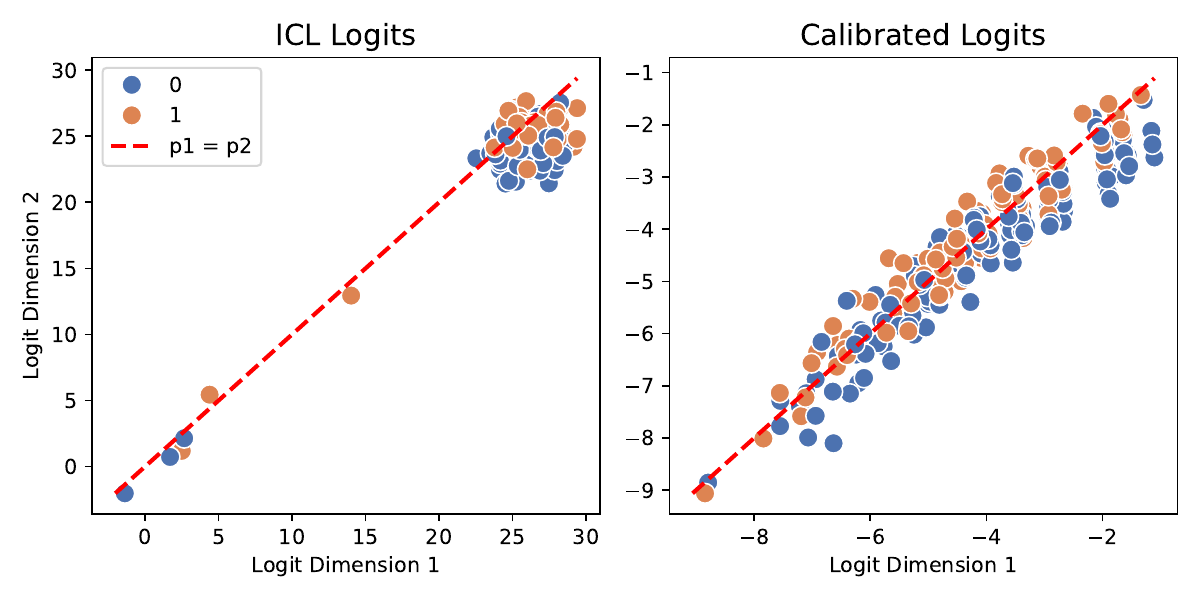}
        \caption{ethos on \texttt{Llama-3.2-1B}.}
        \label{fig:ethos_llama}
    \end{subfigure}
    \caption{Changes in two-dimensional logits before and after calibration under the same decision boundary.}
    \label{fig:decision2}
\end{figure*}

\textbf{Distribution Shift.} 
It can be observed in Figure~\ref{fig:kde2} that for settings with significant ACC improvement (such as the civil and ethos tasks on Llama-3.2-1B), the post-calibration distribution undergoes more pronounced structural changes: probability mass notably concentrates toward high-confidence regions, with sharper peaks and a rightward shift in position, indicating that the model assigns higher and more consistent confidence to correct predictions while maintaining or improving accuracy. In contrast, for tasks or model configurations with limited ACC improvement, the distribution shape changes are relatively moderate, with calibration primarily manifesting as suppression of extreme confidence levels rather than an overall shift. Overall, these results indicate that the effectiveness of calibration is closely related to the model's performance gains on specific tasks.

\textbf{Decision Boundary Shift.} 
As shown in Figure~\ref{fig:decision2}, before calibration, ICL logits often exhibit a loose, approximately linearly separable point cloud structure, with samples primarily distributed near decision boundaries, exhibiting large intra-class variance and a relatively flat implicit manifold. After calibration, as F1 score significantly improves, the logit distribution is noticeably compressed and reorganized. Samples gradually aggregate along low-dimensional manifolds, displaying stronger curvature and structural properties, thereby shifting from "near-linear separation" to "stable separation under nonlinear manifold constraints." This manifold compression effect is particularly prominent in tasks such as Subj and ethos on the \texttt{Llama-3.2-1B model}: while maintaining the original decision boundaries, samples of the same class are pushed away from the boundaries and concentrated along curved trajectories, reflecting that the model learns more discriminative and internally consistent structural representations while improving accuracy. This phenomenon indicates that the improvement in accuracy is not merely a discriminative enhancement at the boundary level but involves compressing and reshaping the data manifold in the logit space, facilitating a transition from linear representations to representations with more nonlinear structure.

\end{document}